\documentclass[11pt]{article}
\usepackage{acl}
\usepackage{times}
\usepackage{latexsym}
\usepackage[T1]{fontenc}
\usepackage[utf8]{inputenc}
\usepackage{microtype}
\usepackage{inconsolata}
\usepackage{graphicx}
\usepackage{booktabs}
\usepackage{multirow}
\usepackage{amsmath}
\usepackage{amssymb}
\usepackage{array}
\usepackage{colortbl}
\usepackage{tikz}
\usetikzlibrary{positioning,calc,arrows.meta}

\newcommand{\bno}{NPR}

\title{Answer Every Label at Once: One-Pass Multi-Label Classification\\with a Pre-Filled Answer Sheet}

\author{Mariia Eremina \\
  Independent Researcher \\
  \texttt{mariia.erem@gmail.com} \\
  \href{https://mariia.ch}{\texttt{mariia.ch}}}

\begin{document}
\maketitle

\begin{abstract}
Multi-label classification asks one question with many options: which of $K$ labels apply to a text? Without
training data, a language model is usually asked about each option separately, in $K$ forward passes, or it writes
out the labels it picks, which gives no scores. We show that one ordinary forward pass suffices: after a prompt that
lists the labels, we append one answer line per label, \mbox{\texttt{label: no}}, and read the probability of ``yes''
at every colon (negative-prefilled readout, \bno). With Qwen3.6-35B-A3B on seven label sets (11 to 567 labels), \bno{}
matches its $K$-pass equivalent, which reads every line in isolation, so one pass loses nothing. Because its prompt
shows the label list, it also scores labels as well as or better than $K$ per-label prompts (at 567 labels, macro AUC
$.900$ vs.\ $.868$, with $2.3\times$ fewer tokens). What is pre-filled matters: ``no'' beats ``unknown'', ``?'' and
``yes'', and small models that fill in their own answers cascade into false ``yes'' answers. Decisions at
$P\ge0.5$ grow conservative beyond 100 labels; calibrating the threshold on 20 labelled documents raises F1 at 567 labels from
$.144$ to $.232$, where a generated list of labels breaks down ($.079$). We release code and a Python package.\footnote{\url{https://github.com/marerem/one-pass-multilabel}; \texttt{pip install npr-readout}}
\end{abstract}

\section{Introduction}

Multi-label classification asks one question with many options: which emotions does a text express, which topics
does a news article cover, which of 567 subject areas does a law concern? Instruction-tuned language models answer
such questions zero-shot in two ways. Asked about one option at a time, they answer yes or no, and the probability of
that answer is a usable score; but $K$ options cost $K$ passes over the text, even with its prefix cached
\citep{langner2025dichotomic}. Asked to write out the options that apply, they need one generation but give no
scores, and at each generated label they tend to favour a single one \citep{ma2025multilabel}. Both recipes were
tested on up to 24 labels.

This work started from Jev, a decision model that answers one question per forward pass \citep{jev}, and from a
simple question: can one pass answer all the options of a question? A causal language model predicts the next token
at every position of its input, not only at the end. We append one answer line per label to the prompt
(\mbox{\texttt{acq: no}}, \mbox{\texttt{alum: no}}, \dots), pre-fill every answer with ``no'', and store the position of
every colon (Figure~\ref{fig:sheet}). One ordinary forward pass then gives $P$(yes) at each colon:
negative-prefilled readout (\bno).

Earlier attempts to score all labels together needed training \citep{song2021labelprompt,yofo}, read every label
at a single position \citep{ma2025multilabel}, or found joint answer slots unusable and fell back to one label at a
time \citep{dllmsetscore}; concurrent SPQ \citep{yan2026spq} does it for images with custom attention masks. To our
knowledge, \bno{} is the first zero-shot method that reads every label of a text at its own position in one pass,
with no custom masks and in any inference engine. One pass loses nothing and runs
2--7$\times$ faster (\S\ref{sec:results}); what is pre-filled decides whether it works (\S\ref{sec:analysis}); and on
long lists, threshold calibration on 20 labelled documents improves its decisions, where generated lists break down.

\section{Method}
\label{sec:method}

\begin{figure}[t]
\centering
\footnotesize
\begin{tikzpicture}[
  tok/.style={draw=blue!35, fill=blue!6, inner sep=1.6pt, font=\ttfamily\footnotesize, minimum height=4.2mm, anchor=west},
  colon/.style={tok, fill=orange!30, draw=orange!80!black, font=\ttfamily\bfseries\footnotesize},
  nl/.style={tok, draw=none, fill=none, text=black!45, font=\footnotesize},
  dots/.style={nl, font=\itshape\footnotesize},
  idx/.style={font=\tiny\sffamily, text=orange!80!black, inner sep=0.5pt},
  val/.style={font=\scriptsize, inner sep=1pt},
  rd/.style={-{Stealth[length=1.6mm]}, orange!80!black, semithick}]
\node[draw=black!30, fill=black!4, text width=7.1cm, inner sep=4pt, anchor=north west, align=left] (P) at (0,0)
 {\textbf{prompt}\\[1pt]\ttfamily Text: GRAIN SHIPS LOADING AT PORTLAND There were six grain ships loading and eight
  ships were waiting to load at Portland, according to the Portland Merchants Exchange.\\[2pt]
  Task: Which topics is the news article about?\\[2pt]
  Labels:\\ - acq\\ - alum\\ \textrm{\itshape\dots\ 90 labels, one per line \dots}\\ - zinc\\[2pt]
  For each label, answer whether it applies. Answer every label on its own line, in this order, as
  \mbox{`label: yes'} or \mbox{`label: no'}.};
\node[anchor=north west, inner sep=0pt, align=left] (H) at ($(P.south west)+(0,-0.2)$)
 {\textbf{answer lines}, appended by us: labels again, each + ``no''};
\node[tok] (a1) at ($(H.south west)+(0,-0.62)$) {acq};
\node[colon, right=0pt of a1] (c1) {:}; \node[tok, right=0pt of c1] (n1) {no}; \node[nl, right=0pt of n1] (r1) {\textbackslash n};
\node[tok, right=1pt of r1] (a2) {alum};
\node[colon, right=0pt of a2] (c2) {:}; \node[tok, right=0pt of c2] (n2) {no}; \node[nl, right=0pt of n2] (r2) {\textbackslash n};
\node[tok, right=1pt of r2] (a3) {barley};
\node[colon, right=0pt of a3] (c3) {:}; \node[tok, right=0pt of c3] (n3) {no}; \node[nl, right=0pt of n3] (r3) {\textbackslash n};
\node[dots, right=0pt of r3] {\dots};
\node[tok] (a4) at ($(a1.west)+(0,-1.45)$) {grain};
\node[colon, right=0pt of a4] (c4) {:}; \node[tok, right=0pt of c4] (n4) {no}; \node[nl, right=0pt of n4] (r4) {\textbackslash n};
\node[dots, right=0pt of r4] (d4) {\dots};
\node[tok, right=1pt of d4] (a5) {ship};
\node[colon, right=0pt of a5] (c5) {:}; \node[tok, right=0pt of c5] (n5) {no}; \node[nl, right=0pt of n5] (r5) {\textbackslash n};
\node[tok, right=1pt of r5] (a6) {trade};
\node[colon, right=0pt of a6] (c6) {:}; \node[tok, right=0pt of c6] (n6) {no}; \node[nl, right=0pt of n6] (r6) {\dots};
\foreach \c/\t in {c1/475, c2/479, c3/484, c4/606, c5/836, c6/906}
  {\node[idx, above=0.5pt of \c] {\t};}
\foreach \c/\v in {c1/.00, c2/.00, c3/.09, c6/.09}
  {\draw[rd] (\c.south) -- ++(0,-0.3) node[val, below] {\v};}
\foreach \c/\v in {c4/1.00, c5/.93}
  {\draw[rd] (\c.south) -- ++(0,-0.3) node[val, below] {\textbf{\v}\,\checkmark};}
\node[draw=orange!80!black, fill=orange!6, text width=7.1cm, inner sep=3.5pt, anchor=north west, align=left,
      font=\footnotesize] at ($(a4.south west)+(0,-0.68)$)
 {\textbf{Input:} the 933 tokens (prompt + answer lines) \emph{and} the stored position of every ``:'',
  \mbox{$t = (475, 479, 484, \dots, 931)$}, one per label.\\
  \textbf{One forward pass:} $P(\text{yes})$ at each stored position (\checkmark\ = gold label).};
\end{tikzpicture}
\caption{\bno{} on a real Reuters article (Qwen3.6). Positions index the full input, including the omitted system
message. A pre-filled ``no'' is only context for later lines. Only the two gold labels reach $0.5$.}
\label{fig:sheet}
\end{figure}
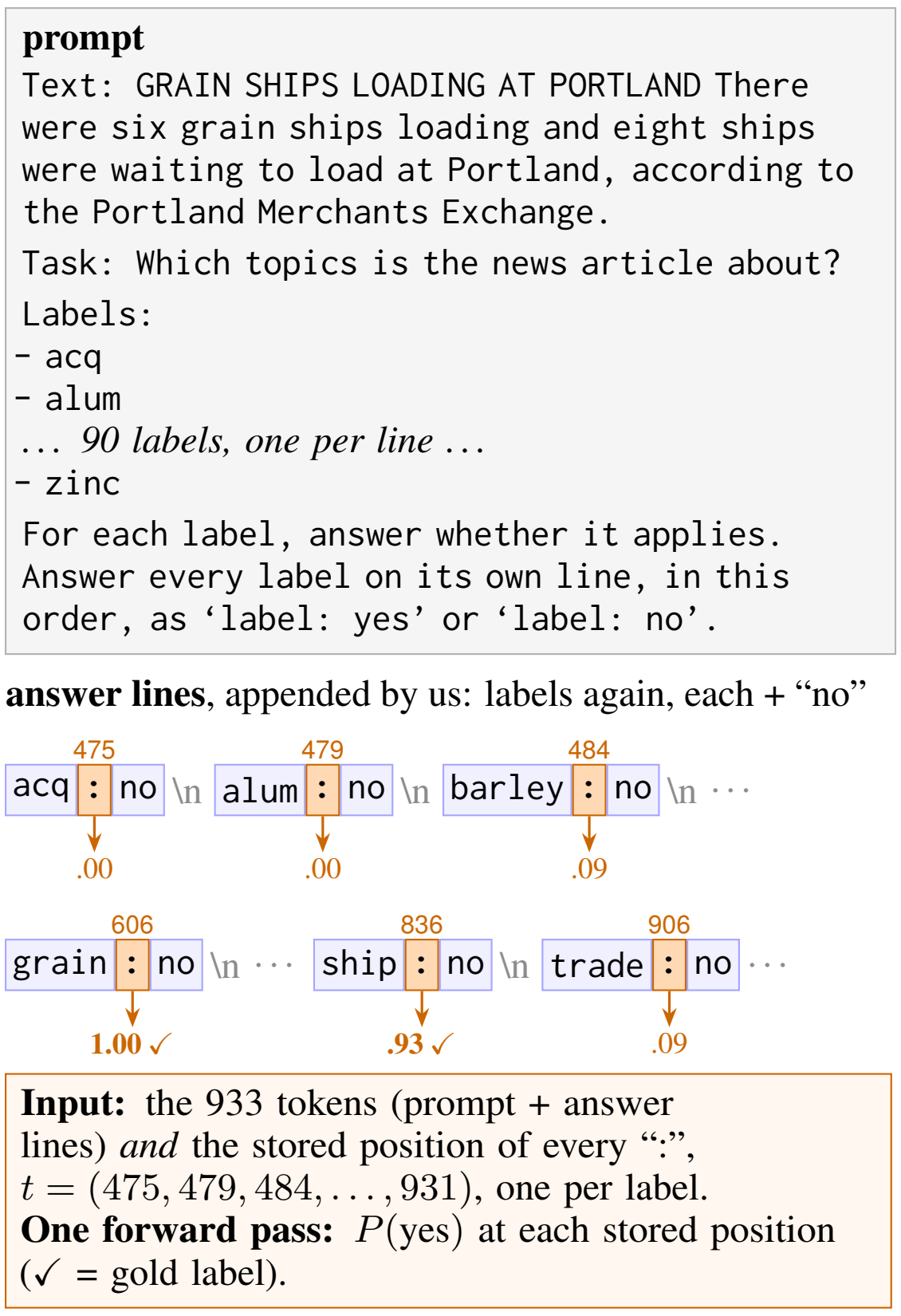

\paragraph{One input, stored positions.} For a text $x$ and labels $\ell_1,\dots,\ell_K$ we build one input
(Figure~\ref{fig:sheet}): the prompt (text, question, label list, instruction) followed by one answer line
\mbox{\texttt{$\ell_i$: no}} per label, in the order of the list; together these lines are the \emph{answer
sheet}. While building it we store $t_i$, the position of the
colon in line $i$. One forward pass predicts the next token at every position; we keep only $t_1,\dots,t_K$ and, with
\mbox{$s_i(w) = \log p_\theta(w \mid \text{tokens}_{\le t_i})$}, renormalise over ``yes'' and ``no'':
\begin{equation}
P(\ell_i \mid x) = \sigma\big(s_i(\text{yes}) - s_i(\text{no})\big).
\end{equation}
A label is predicted if $P(\ell_i \mid x) \ge 0.5$; scores are raw, without calibration.

\paragraph{Alternatives.} Line $i$ is read with lines \mbox{$1,\dots,i-1$} as context, so what we write after each colon
can change later answers; \bno{} fixes it to ``no''. We compare other pre-filled tokens (``unknown'' as in
\citealp{yofo}, ``?'', ``yes'', or nothing, \emph{blank}); \emph{Jacobi} \citep{santilli2023parallel}, which fills in
the model's own answers and reads again until no answer changes; and \emph{isolated lines}, the $K$-pass equivalent of \bno{}: each line sees the full prompt but no other answer
line.

\begin{table*}[t]
\centering
\small
\setlength{\tabcolsep}{4pt}
\resizebox{\textwidth}{!}{\begin{tabular}{llcccccccc}
\toprule
\multicolumn{2}{l}{Method} & Passes & SemEval E-c & GoEmotions & Reuters & EUR-LEX & MultiEURLEX L1 & MultiEURLEX L2 & MultiEURLEX L3 \\
 & & & $K$=11 & $K$=28 & $K$=90 & $K$=100 & $K$=21 & $K$=127 & $K$=567 \\
\midrule
\multirow{4}{*}{\shortstack[l]{\textit{Answer sheet}\\\textit{(ours)}}} & \bno{} (pre-filled `no') & 1 & 0.849 & 0.854 & 0.994 & \textbf{0.902} & 0.841 & \textbf{0.888} & 0.900 \\
 & Pre-filled `unknown' (YOFO) & 1 & 0.796 & 0.805 & 0.936 & 0.852 & 0.800 & 0.818 & 0.807 \\
 & Jacobi (own answers) & 2.2--4.7 & \textbf{0.851} & 0.841 & 0.994 & 0.900 & \textbf{0.847} & 0.872 & \textbf{0.912} \\
 & Isolated lines & $K$ & 0.830 & 0.851 & \textbf{0.995} & 0.896 & 0.842 & 0.884 & 0.902 \\
\midrule
\multirow{4}{*}{\textit{Baselines}} & Per-label prompts & $K$ & 0.844 & 0.840 & 0.981 & 0.862 & 0.819 & 0.863 & 0.868 \\
 & Compare-to-None & 1 & 0.804 & 0.816 & 0.986 & 0.784 & 0.781 & 0.808 & 0.813 \\
 & Zero-shot NLI & $K$ & 0.840 & \textbf{0.860} & 0.931 & 0.794 & 0.735 & 0.792 & 0.831 \\
 & Embedding similarity & 1 & 0.712 & 0.742 & 0.896 & 0.794 & 0.790 & 0.837 & 0.844 \\
\bottomrule
\end{tabular}
}
\caption{Macro AUC (LLM rows: Qwen3.6). \emph{Answer sheet}: \bno{} and other ways to fill or read the sheet
(\S\ref{sec:method}). \emph{Baselines}: \S\ref{sec:setup}. Passes: forward passes per document ($K$ = number of
labels; Jacobi: mean). Best per column in bold; intervals and set sizes in Table~\ref{tab:ci}.}
\label{tab:main}
\end{table*}

\begin{figure}[t]
\centering
\includegraphics[width=\columnwidth]{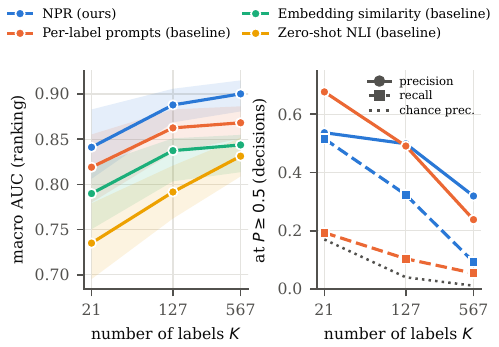}
\caption{The label set grows on the same MultiEURLEX documents (EuroVoc levels 1--3), Qwen3.6. Left: macro AUC,
with 95\% bootstrap bands. Right: precision (circles) and recall (squares, dashed) at $P\ge0.5$ for \bno{} and
per-label prompts; dotted: chance.}
\label{fig:scaling}
\end{figure}

\section{Experimental setup}
\label{sec:setup}

\paragraph{Data.} We use seven test sets with 11 to 567 labels. Two hold short texts labelled with emotions:
SemEval-2018 E-c \citep[11 emotions, tweets;][]{mohammad2018semeval} and GoEmotions \citep[28 labels,
Reddit;][]{demszky2020goemotions}. Two hold longer documents labelled with topics: Reuters-21578 ModApte
\citep[90 topics;][]{lewis1997reuters} and EUR-LEX from LexGLUE \citep[100 EuroVoc concepts;][]{chalkidis2022lexglue}.
The last three come from MultiEURLEX \citep{chalkidis2021multieurlex}: the same English test documents, labelled at
EuroVoc levels 1, 2 and 3 (21, 127 and 567 labels), so that the label set grows on the same documents. We shorten each document to its
first 300 words. We sample 200 documents per test set (SemEval, GoEmotions) or 100 (the others); all methods see
the same ones. Long label descriptions are tested on arXiv papers (Appendix~\ref{app:arxiv}).

\paragraph{Models.} Our main model is Qwen3.6-35B-A3B (3B active parameters), run as a
3-bit GGUF quantisation (UD-IQ3\_S) in llama.cpp on an Apple M4 Pro laptop (24\,GB). For the analysis we add three
small models in bf16: Llama-3.2-3B-Instruct, Qwen3-4B-Instruct-2507 and Gemma-3-4B-it. Labels
are given by name, in the dataset's own order. All prompts open with the system
message of the open-source \texttt{jevify} package, our starting point (Appendix~\ref{app:prompt}); a rule fixed in advance on held-out documents kept it (Appendix~\ref{sec:prompt}).

\paragraph{Baselines.} We compare against four baselines. Our primary baseline, \emph{per-label prompts}, queries one label at a time
\citep{langner2025dichotomic}: each label
receives its own yes/no question, the shared prefix is cached, and the score is read exactly as in \bno{}. It differs from \bno{} in
two ways: it never shows the label list, and it answers each label in a separate pass; isolated lines remove only the
second. \emph{Zero-shot NLI} \citep{yin2019zeroshot} casts each label as a hypothesis (``This text is about
\{label\}.'') and scores it with a DeBERTa-v3-large cross-encoder fine-tuned for NLI
\citep{he2023debertav3,laurer2023universal}, taking $P$(entailment) against contradiction, one pass per label.
\emph{Embedding similarity} encodes the text and each hypothesis independently with BGE-large-en-v1.5
\citep{xiao2024cpack} and uses their cosine. A \emph{generated list} \citep{ma2025multilabel} asks with \bno{}'s prompt for the labels that
apply, giving decisions but no scores (Appendix~\ref{app:list}); \emph{Compare-to-None} \citep{ma2025multilabel}
scores that prompt in one pass, $\sigma(S(\ell)-S(\texttt{none}))$, from each label's first token at the first
answer position.

\paragraph{Metrics.} Our main metric is macro ROC AUC: how well each label's scores rank the documents, averaged over
the labels in the sample; it needs no calibration. Label ranking average precision
(LRAP) instead ranks the labels within each document. For yes/no decisions, we report micro precision, recall and F1 at $P\ge0.5$. We report 95\% percentile bootstrap intervals over 1000 resamples of the
documents; a difference between two methods, computed on the same resamples, is significant when its interval excludes
zero.

\section{Results}
\label{sec:results}

\paragraph{One pass is enough.} \bno{} matches isolated lines, its $K$-pass equivalent, on all seven label sets: no
paired difference is significant ($|\Delta|\le.019$; Table~\ref{tab:main}). It matches or exceeds $K$ per-label
prompts everywhere, significantly on four of the seven ($+.012$ to $+.040$).
This gain comes from the label list: with the labels only on the sheet, \bno{} falls below per-label prompts ($.802$
vs.\ $.863$ at $K{=}127$, $.812$ vs.\ $.868$ at $K{=}567$; Table~\ref{tab:sheet}). Answering jointly helps within documents: \bno{} ranks a document's labels (LRAP)
better than isolated lines on four label sets, worse only on EUR-LEX (Table~\ref{tab:rank}). Against zero-shot NLI, \bno{} is clearly better on the five document-level label sets
($+.063$ to $+.108$) and on par on the two emotion datasets, whose short texts and plain labels (``joy'') resemble NLI
training pairs. It beats Compare-to-None on all seven ($+.007$ to $+.118$); at 567 labels, 257 labels share their
first token with another label and cannot be told apart. With small models, \bno{} also beats per-label
prompts for Llama-3.2-3B and Qwen3-4B (significant in seven of eight cases) and ties with Gemma-3-4B
(Table~\ref{tab:small}).

\paragraph{Cost.} \bno{} reads the text once and each label twice, in the list and on its answer line. At $K{=}567$ it processes 6.2k tokens per document in one pass, versus 14.5k
tokens in 567 passes for cached per-label prompts (Table~\ref{tab:cost}). On our laptop, where llama.cpp runs the cached continuations one by one, \bno{} is $3\times$ faster than
per-label prompts at $K{=}21$ and $7\times$ at $K{=}567$ (9.6 vs.\ 67\,s). Batched serving narrows the gap: in vLLM,
reading each line as its own prefix-cached request took $2.2\times$ as long as one pass (Qwen3-4B, 8 documents).

\paragraph{Scaling with $K$.} Figure~\ref{fig:scaling} grows the label set on fixed documents from 21 to 567 labels. \bno{} ranks above the three scoring baselines at every level, and its
lead over per-label prompts grows with $K$ ($+.022$, $+.025$, $+.032$; significant from $K{=}127$). As the levels also differ in granularity, we score 21 fixed level-3 labels,
alone or among 106 or 546 others (three random draws; Table~\ref{tab:distract}). Their AUC stays at $.92$--$.94$, so
AUC rises with $K$ through finer labels, not longer lists, while their recall falls from $.63$ to $.14$; isolated
lines lose less ($.79$ to $.59$), so the pre-filled answers above each line explain part of the drop. A BGE shortlist of 100 labels misses 31\% of the gold
labels at $K{=}567$ and lowers \bno{}'s AUC to $.874$, but makes it $4\times$ faster and raises F1 from $.144$ to $.204$,
well above per-label prompts on the same shortlist ($.093$; Table~\ref{tab:short}).

\paragraph{Decisions.} Up to 90 labels, \bno{} predicts about as many labels as the gold at $P\ge0.5$ (1.6--3.4
vs.\ 1.1--3.6 per document; recall $.50$--$.79$). On the EuroVoc sets with 100 or more labels it still predicts 2--3
while the gold grows to 5--6.5, so recall falls to $.24$, $.32$ and $.09$ (Figure~\ref{fig:scaling}, right). Up to $K{=}127$, Qwen3.6's generated
lists are about as good as these decisions (micro F1; Table~\ref{tab:listgen}), then break down; at $K{=}567$ they name 65 labels per document (gold 6.5), invent labels in a third of them,
and reach F1 $.079$ vs.\ $.144$. Over four models and 19 settings, \bno{} is
significantly better in 8 and worse in 2, and with threshold calibration better in 9 and never worse; 20 labelled
documents suffice (Table~\ref{tab:listfew}).

\section{What to write on the sheet}
\label{sec:analysis}

\paragraph{Self-filled sheets cascade.} Qwen3.6's Jacobi sheet agrees with \bno{} ($\kappa=.39$--$.92$). With small models on long lists, once a few lines say ``yes'', later lines follow
(Figure~\ref{fig:cascade}): on EUR-LEX, Llama-3.2-3B's Jacobi sheet holds 64.9 labels per document against 5.2 gold
(AUC $.866\to.739$). Forcing one early false ``yes'' adds 5.2 (Reuters) and 13.3 (EUR-LEX) ``yes'' answers below it
on that sheet and none on the \bno{} sheet (Table~\ref{tab:forced}): a pre-filled ``no'' fixes every line's context,
so early mistakes cannot spread.

\paragraph{The placeholder.} ``No'' gives the highest mean AUC and set sizes closest to gold for the three small
models, and beats ``unknown'' for Qwen3.6 (Figure~\ref{fig:placeholder}). At $K{=}127$ and 567
(Table~\ref{tab:sheet}), pre-filling ``?'', ``unknown'' or ``yes'' makes Qwen3.6 say yes to 46--565 labels per document
instead of 2--3, and ``yes'' inverts the ranking (AUC $.28$, $.19$). The token must read as a negative answer: with answer codes ``A''/``B''
defined in the prompt, pre-filling ``B'' comes close to \bno{} ($.873$, $.897$).

\paragraph{Earlier lines steer later ones.} With ``no'' pre-filled, Qwen3.6 grows more conservative down the list:
reordering the labels shows that moving the same label in the same document from the first line to the last lowers a gold label's log-odds by $3.4$ ($K{=}127$) and $3.6$
($K{=}567$). This lowers recall and the ranking within documents (LRAP $.487$ to $.372$ at $K{=}127$) but barely
changes macro AUC (at most $.013$; Table~\ref{tab:sheet}), which ignores a shift a label receives in every document.

\section{Related work}

\paragraph{One pass, many answers.} Trained encoders answer every option in one pass, with a yes/no mask per option
\citep{yang2022unimc} or a learned label prompt \citep{song2021labelprompt}; trained decoders map labels to output
tokens \citep{salsa,koa} or schema slots \citep{gliguard}. YOFO \citep{yofo} reads yes/no before an ``unknown''
placeholder after each requirement, as we read at the colon; without fine-tuning, its accuracy drops sharply after
the first requirement. SPQ's masked suffixes \citep{yan2026spq} are our isolated lines in one pass; IPPD
\citep{ippd} masks questions to match separate prompts. Where dLLM-SetScore's diffusion model calls the first of
several slots positive on 99--100\% of inputs \citep{dllmsetscore}, our first lines say yes in at most 31\%.

\paragraph{Shared context.} Answering several instructions in one prompt can help \citep{son2024mti}, and earlier
questions help vision-language models answer later ones \citep{guo2026readtogether}; the label list plays this role
for \bno{}. Classifier chains \citep{read2011chains} condition each label on earlier decisions; the self-filled sheet
is a zero-shot chain computed by Jacobi iteration \citep{santilli2023parallel}, and \bno{} fixes every earlier
decision to ``no''. Our position and placeholder effects resemble known biases \citep{liu2024lost,zhao2021calibrate}.
For thousands of labels, zero-shot LLMs rerank a shortlist \citep{zhu-zamani-2024-icxml}.

\section{Conclusion}

A pre-filled answer sheet lets a language model answer all $K$ options of a multi-label question in one ordinary
forward pass, zero-shot: on every label set we tested, up to 567 labels, it ranks them as well as $K$ isolated passes
and at least as well as $K$ per-label prompts, 2--7$\times$ faster. What is pre-filled decides whether this works:
``no'' fixes every line's context, while ``unknown'', ``?'' or ``yes'' make the model say yes to most labels, and a
small model's own early ``yes'' answers spread to later lines. Decisions at $P\ge0.5$ hold up to 90 labels; beyond
that, calibrating the threshold on 20 labelled documents improves them, where generated lists break down.
The readout could answer any set of yes/no questions about one text, e.g. whether an answer meets each
criterion of a checklist, or whether a message breaks any content rule.

\section*{Limitations}

We evaluate one large model, in a 3-bit quantisation, and three small models; other model families may behave
differently. As a proxy for the quantisation, we reran Qwen3-4B in llama.cpp (Table~\ref{tab:quant}): 8-bit weights
match bf16 within $.003$ AUC, while a harsher 3-bit format (IQ3\_XXS) lowers \bno{} by up to $.056$ and per-label
prompts by up to $.041$; \bno{} stays ahead on all four datasets. We could not run the 35B model unquantised. All data are in English, and documents are cut to their first 300 words, so full-length documents are
not tested. Except for the arXiv papers, the benchmarks predate the models and may be part of their training data.
Timings are from one laptop with llama.cpp and are meant for relative comparison, not as serving throughput.
Against a batched, prefix-cached server the speed gain is moderate ($2.2\times$ in our vLLM test); the stronger
advantages are simplicity (one ordinary forward pass), no dependence on a prefix cache, and low latency, since each
document is answered in a single request. Each
dataset is evaluated on a sample of 100--200 documents, so small differences are within the intervals, and we do not
correct for multiple comparisons. On long label lists \bno{} is too conservative at the 0.5 threshold (1.9 predicted
vs.\ 6.5 gold labels at $K{=}567$), partly because of the position effect in \S\ref{sec:analysis}; only the comparison with generated lists tunes a
cut-off, on labelled documents that are not evaluated. Long label descriptions are tested on one dataset of 40 labels only, and label sets of thousands (which
would need retrieval) are not tested. Gold arXiv categories are chosen by authors and are incomplete. All LLM prompts
except the check in Appendix~\ref{sec:prompt} use the \texttt{jevify} system message. \bno{} needs the model's
log-probabilities at chosen input positions, which open-weight models give but many hosted APIs do not.

\bibliography{refs}

\appendix
\setcounter{topnumber}{4}\setcounter{bottomnumber}{3}\setcounter{totalnumber}{8}\setcounter{dbltopnumber}{3}
\renewcommand{\topfraction}{0.9}\renewcommand{\bottomfraction}{0.8}\renewcommand{\textfraction}{0.05}
\renewcommand{\floatpagefraction}{0.75}\renewcommand{\dbltopfraction}{0.95}\renewcommand{\dblfloatpagefraction}{0.75}

\section{Prompt}
\label{app:prompt}

System message (from the open-source \texttt{jevify} package, v0.0.1, Apache-2.0):
\begin{quote}\small\ttfamily
You are a System One model: you read a state and answer one question about it with exactly one of the allowed
answers. Do not explain.
\end{quote}
User message (task question per dataset, e.g.\ ``Which topics is the news article about?''):
\begin{quote}\small\ttfamily
Text:\\ \{text\}\\[2pt]
Task: \{task\}\\ Labels:\\ - \{label 1\}\\ - \{label 2\}\\ \dots\\[2pt]
For each label, answer whether it applies. Answer every label on its own line, in this order, as `label: yes` or
`label: no`.
\end{quote}
System and user message are formatted with the model's chat template, which ends with the header of the assistant turn (for Qwen, \texttt{<|im\_start|>assistant}, once, with thinking disabled). Directly after it we append the sheet \texttt{\{label 1\}: no}\textbackslash n\texttt{\{label 2\}: no} \dots; the whole sequence is one input, and nothing is generated.
Per-label prompts use the user message ``Text:\ \{text\} Question: \{task\} Does the label ``\{label\}'' apply to
the text? Answer yes or no.'', formatted with the same chat template and followed by ``Answer:'', where the score is read;
they never show the label list. The NLI statement is ``This text expresses \{label\}.'' for the emotion datasets and ``This text is about
\{label\}.'' for the others; the text is the premise, cut to 512 tokens.

\section{Long label descriptions}
\label{app:arxiv}
We add 200 computer-science papers submitted to arXiv in November 2026, after the models' training data, with the 40
cs categories as labels, given by name alone or with arXiv's official description; gold labels are the authors' own
categories. \bno{} is again best (Table~\ref{tab:arxiv}), ahead of per-label prompts by $.041$ with names and $.030$
with descriptions; descriptions quadruple the prompt (0.7k to 3.0k tokens) without raising AUC ($-.007$, not
significant) and trade recall ($.80\to.68$) for precision ($.45\to.54$).

\begin{table}[htbp]
\centering
\small
\setlength{\tabcolsep}{3.5pt}
\resizebox{\columnwidth}{!}{\begin{tabular}{lccccccccc}
\toprule
 & & \multicolumn{4}{c}{Label names} & \multicolumn{4}{c}{Names + descriptions} \\
Method & Passes & AUC & AUC$_{\ge5}$ & P & R & AUC & AUC$_{\ge5}$ & P & R \\
\midrule
\bno{} (ours) & 1 & \textbf{0.961} & 0.956 & 0.45 & 0.80 & \textbf{0.954} & 0.955 & 0.54 & 0.68 \\
\midrule
Per-label prompts (baseline) & $K$ & 0.921 & 0.907 & 0.53 & 0.46 & 0.924 & 0.935 & 0.46 & 0.62 \\
Zero-shot NLI (baseline) & $K$ & 0.829 & 0.861 & 0.17 & 0.71 & 0.727 & 0.728 & 0.06 & 0.96 \\
Embedding similarity (baseline) & 1 & 0.889 & 0.892 & -- & -- & 0.869 & 0.879 & -- & -- \\
\bottomrule
\end{tabular}
}
\caption{arXiv cs papers (40 labels, 200 papers; LLM: Qwen3.6): macro AUC over the 31 categories present and over the 15 with at least five (AUC$_{\ge5}$); micro precision and recall at $P\ge0.5$ (chance P: $.04$).}
\label{tab:arxiv}
\end{table}

\begin{table}[htbp]
\centering
\small
\resizebox{\columnwidth}{!}{\begin{tabular}{llrrrrrr}
\toprule
 & & & \multicolumn{2}{c}{\bno{}} & \multicolumn{2}{c}{Per-label prompts} & \\
\cmidrule(lr){4-5}\cmidrule(lr){6-7}
Labels & Shortlist & recall & AUC & F1 & AUC & F1 & s/doc \\
\midrule
127 & all & 1 & .888 & .392 & .863 & .172 & 2.7 / 15.8 \\
 & top 32 & .693 & .868 & .387 & .862 & .166 & 1.4 / 4.8 \\
 & top 100 & .977 & .894 & .407 & .866 & .172 & 2.4 / 13.2 \\
\midrule
567 & all & 1 & .900 & .144 & .868 & .088 & 9.6 / 67.0 \\
 & top 32 & .331 & .849 & .180 & .844 & .069 & 1.3 / 4.6 \\
 & top 100 & .689 & .874 & .204 & .864 & .093 & 2.3 / 12.8 \\
\bottomrule
\end{tabular}
}
\caption{Shortlist then score on MultiEURLEX L2 and L3 (Qwen3.6): the top-$k$ labels by BGE-large similarity, the
share of gold labels they contain (recall), then \bno{} (one pass over the shortlist) or per-label prompts ($k$
passes). Labels outside the shortlist rank below it and are never predicted. F1: micro, at $P\ge.5$.}
\label{tab:short}
\end{table}

\section{Generated lists}
\label{app:list}
The generated list uses \bno{}'s system message, text, task and label list; the instruction asks for ``the labels that
apply, one per line, exactly as written above'', or \texttt{none}. One label per line, because some EuroVoc names
contain commas. Decoding is greedy, with at most 1024 new tokens; a line cut by that cap is not parsed. A line counts
when it equals a label after normalising case, whitespace, list markers, quotes and trailing punctuation; we also
accept several labels on one line, \texttt{label: yes} lines and a lead-in ending in a colon. No answer needed these
repairs. Lines that match no label count as invented: Llama-3.2-3B writes ``laughter'' or ``aluminum'' (the label is
\texttt{alum}), Qwen3.6 at $K{=}567$ EuroVoc-like terms that are not on the list.
The held-out cut-off maximises micro F1 on the documents after the reported ones (up to document 500), choosing among
the midpoints between observed scores, and is applied unchanged to the reported documents
(Table~\ref{tab:listgen}); Table~\ref{tab:listfew} chooses it on only $n$ of these documents.

\begin{table*}[htbp]
\centering
\small
\resizebox{\textwidth}{!}{\begin{tabular}{llrrrrrrrrr}
\toprule
 & & \multicolumn{5}{c}{Generated list} & \multicolumn{2}{c}{\bno{}, $P\ge.5$} & \multicolumn{2}{c}{\bno{}, held-out cut-off} \\
\cmidrule(lr){3-7}\cmidrule(lr){8-9}\cmidrule(lr){10-11}
Model & Dataset ($K$) & labels (gold) & invented & capped & tokens & F1 & F1 & $\Delta$ & F1 ($t$) & $\Delta$ \\
\midrule
Qwen3.6 & SemEval (11) & 1.7 (2.4) & 0\% & 0\% & 4 & .633 & .606 & $-$.028 & .654 ($-$1.5) & +.021 \\
 & GoEmotions (28) & 1.5 (1.1) & 0\% & 0\% & 3 & .333 & .404 & +.071$^*$ & .399 (0.2) & +.067$^*$ \\
 & Reuters (90) & 2.5 (1.4) & 0\% & 0\% & 6 & .639 & .695 & +.056 & .676 (3.6) & +.037 \\
 & EUR-LEX (100) & 6.3 (5.2) & 0\% & 0\% & 22 & .337 & .302 & $-$.035 & .374 ($-$1.9) & +.037 \\
 & MEURLEX L1 (21) & 3.8 (3.6) & 0\% & 0\% & 14 & .530 & .526 & $-$.004 & .546 ($-$3.1) & +.017 \\
 & MEURLEX L2 (127) & 4.6 (5.1) & 4\% & 0\% & 24 & .382 & .392 & +.011 & .420 ($-$1.9) & +.038$^*$ \\
 & MEURLEX L3 (567) & 64.7 (6.5) & 33\% & 22\% & 300 & .079 & .144 & +.065$^*$ & .239 ($-$3.6) & +.160$^*$ \\
\midrule
Llama-3.2-3B & SemEval (11) & 2.0 (2.4) & 6\% & 0\% & 6 & .596 & .549 & $-$.047$^*$ & .589 ($-$2.4) & $-$.008 \\
 & GoEmotions (28) & 2.4 (1.1) & 2\% & 5\% & 59 & .183 & .258 & +.075$^*$ & .265 ($-$0.2) & +.082$^*$ \\
 & Reuters (90) & 3.1 (1.4) & 9\% & 16\% & 172 & .427 & .419 & $-$.008 & .564 (1.6) & +.137$^*$ \\
 & EUR-LEX (100) & 6.2 (5.2) & 13\% & 5\% & 75 & .227 & .293 & +.066$^*$ & .299 ($-$0.3) & +.072$^*$ \\
\midrule
Qwen3-4B & SemEval (11) & 1.8 (2.4) & 2\% & 0\% & 5 & .605 & .605 & +.000 & .587 (2.6) & $-$.018 \\
 & GoEmotions (28) & 1.9 (1.1) & 0\% & 0\% & 6 & .270 & .319 & +.049$^*$ & .337 (8.7) & +.067$^*$ \\
 & Reuters (90) & 1.7 (1.4) & 8\% & 0\% & 6 & .595 & .663 & +.067$^*$ & .655 (9.9) & +.059 \\
 & EUR-LEX (100) & 8.9 (5.2) & 32\% & 0\% & 39 & .291 & .331 & +.040$^*$ & .331 ($-$1.4) & +.040$^*$ \\
\midrule
Gemma-3-4B & SemEval (11) & 1.6 (2.4) & 0\% & 0\% & 5 & .538 & .632 & +.095$^*$ & .632 ($-$1.5) & +.094$^*$ \\
 & GoEmotions (28) & 1.4 (1.1) & 0\% & 0\% & 4 & .268 & .266 & $-$.002 & .274 (2.7) & +.006 \\
 & Reuters (90) & 1.4 (1.4) & 1\% & 0\% & 3 & .527 & .492 & $-$.034 & .545 (8.5) & +.019 \\
 & EUR-LEX (100) & 5.5 (5.2) & 1\% & 0\% & 19 & .285 & .203 & $-$.082$^*$ & .280 ($-$5.2) & $-$.006 \\
\bottomrule
\end{tabular}
}
\caption{Generated list vs.\ \bno{} on the reported documents. Generated list: labels named per document (gold), documents with an invented label,
lists that hit the 1024-token cap, new tokens per document (mean), micro F1. \bno{}: micro F1 at $P\ge.5$ and at the
cut-off $t$ (log-odds) chosen on held-out documents; $\Delta$ = \bno{} $-$ list, $^*$ paired 95\% bootstrap interval
excludes zero.}
\label{tab:listgen}
\end{table*}

\begin{table*}[htbp]
\centering
\small
\resizebox{\textwidth}{!}{\begin{tabular}{llrrrrrr}
\toprule
Model & Dataset & list & $P\ge.5$ & $n{=}10$ & $n{=}20$ & $n{=}50$ & all held-out \\
\midrule
Qwen3.6 & SemEval & .633 & .606 & .635 \tiny[.60, .66] & .643 \tiny[.61, .66] & .647 \tiny[.64, .66] & .654 (300) \\
 & GoEmotions & .333 & .404 & .386 \tiny[.32, .43] & .391 \tiny[.35, .43] & .394 \tiny[.36, .43] & .399 (300) \\
 & Reuters & .639 & .695 & .677 \tiny[.62, .72] & .680 \tiny[.64, .72] & .685 \tiny[.65, .72] & .676 (400) \\
 & EUR-LEX & .337 & .302 & .365 \tiny[.35, .38] & .367 \tiny[.35, .38] & .370 \tiny[.36, .38] & .374 (400) \\
 & MEURLEX L1 & .530 & .526 & .526 \tiny[.46, .55] & .535 \tiny[.51, .55] & .540 \tiny[.52, .55] & .546 (400) \\
 & MEURLEX L2 & .382 & .392 & .402 \tiny[.36, .43] & .409 \tiny[.37, .43] & .415 \tiny[.38, .43] & .420 (400) \\
 & MEURLEX L3 & .079 & .144 & .230 \tiny[.21, .24] & .232 \tiny[.21, .24] & .234 \tiny[.22, .24] & .239 (400) \\
\midrule
Llama-3.2-3B & SemEval & .596 & .549 & .583 \tiny[.55, .60] & .588 \tiny[.57, .60] & .589 \tiny[.58, .60] & .589 (300) \\
 & GoEmotions & .183 & .258 & .236 \tiny[.19, .27] & .246 \tiny[.20, .27] & .258 \tiny[.23, .27] & .265 (300) \\
 & Reuters & .427 & .419 & .537 \tiny[.44, .57] & .550 \tiny[.52, .57] & .557 \tiny[.54, .57] & .564 (400) \\
 & EUR-LEX & .227 & .293 & .287 \tiny[.25, .30] & .291 \tiny[.27, .30] & .294 \tiny[.28, .30] & .299 (400) \\
\midrule
Qwen3-4B & SemEval & .605 & .605 & .578 \tiny[.53, .60] & .583 \tiny[.56, .60] & .586 \tiny[.57, .60] & .587 (300) \\
 & GoEmotions & .270 & .319 & .318 \tiny[.27, .34] & .326 \tiny[.30, .34] & .332 \tiny[.32, .34] & .337 (300) \\
 & Reuters & .595 & .663 & .621 \tiny[.52, .68] & .637 \tiny[.58, .68] & .647 \tiny[.60, .68] & .655 (400) \\
 & EUR-LEX & .291 & .331 & .327 \tiny[.31, .34] & .330 \tiny[.32, .33] & .332 \tiny[.33, .34] & .331 (400) \\
\midrule
Gemma-3-4B & SemEval & .538 & .632 & .611 \tiny[.56, .63] & .617 \tiny[.58, .63] & .624 \tiny[.61, .63] & .632 (300) \\
 & GoEmotions & .268 & .266 & .249 \tiny[.13, .28] & .264 \tiny[.22, .28] & .272 \tiny[.26, .29] & .274 (300) \\
 & Reuters & .527 & .492 & .530 \tiny[.49, .55] & .532 \tiny[.50, .55] & .537 \tiny[.52, .55] & .545 (400) \\
 & EUR-LEX & .285 & .203 & .268 \tiny[.24, .28] & .274 \tiny[.26, .28] & .277 \tiny[.27, .28] & .280 (400) \\
\bottomrule
\end{tabular}
}
\caption{\bno{}'s micro F1 on the reported documents when the cut-off is chosen on only $n$ labelled held-out
documents: mean over 200 random draws of $n$, with 5th--95th percentile; last column: all held-out documents (count).
List and $P\ge.5$ as in Table~\ref{tab:listgen}.}
\label{tab:listfew}
\end{table*}

\section{Additional results}

\begin{figure*}[htbp]
\centering
\includegraphics[width=\textwidth]{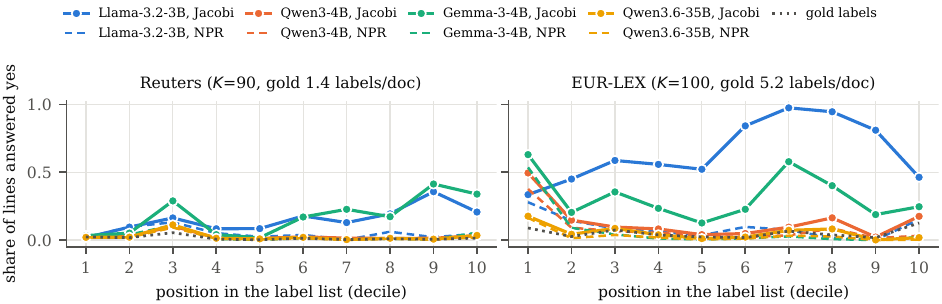}
\caption{Share of lines answered ``yes'' by position in the label list (deciles), first 100 documents. Solid: Jacobi
(the model's own answers); dashed: \bno; dotted: share of gold labels, so that frequent labels are not mistaken for a
cascade.}
\label{fig:cascade}
\end{figure*}

\begin{table}[htbp]
\centering
\small
\setlength{\tabcolsep}{3pt}
\resizebox{\columnwidth}{!}{\begin{tabular}{llcccccc}
\toprule
 & & & & \multicolumn{2}{c}{Jacobi} & \multicolumn{2}{c}{\bno{}} \\
\cmidrule(lr){5-6} \cmidrule(lr){7-8}
Model & Dataset & Lines after & Gold after & own & forced & own & forced \\
\midrule
Llama-3.2-3B & Reuters & 80 & 1.1 & 13.4 & 18.6 & 4.2 & 3.0 \\
Llama-3.2-3B & EUR-LEX & 89 & 4.2 & 61.1 & 74.4 & 6.5 & 6.2 \\
Qwen3-4B & Reuters & 80 & 1.1 & 2.3 & 2.5 & 1.8 & 2.0 \\
Qwen3-4B & EUR-LEX & 89 & 4.2 & 8.5 & 9.3 & 4.2 & 4.6 \\
\bottomrule
\end{tabular}
}
\caption{Forcing one early ``yes'' (first 100 documents). Per document we take the first line from 10\% of the list on
that is not gold and that the model's own (Jacobi) sheet answers ``no'', and force it to ``yes''. Mean ``yes''
answers ($P\ge0.5$) on the lines after it, without (own) and with the forced ``yes''; Jacobi re-reads until no other
line changes.}
\label{tab:forced}
\end{table}

\begin{figure*}[htbp]
\centering
\includegraphics[width=\textwidth]{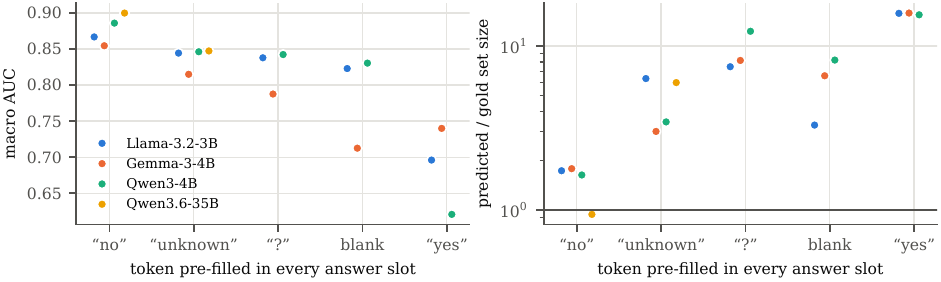}
\caption{Token pre-filled in every answer slot, averaged over SemEval, GoEmotions, Reuters and EUR-LEX. Left: macro AUC;
right: predicted / gold set size (geometric mean, log scale). Qwen3.6 was run with ``no'' and ``unknown'' only.}
\label{fig:placeholder}
\end{figure*}

\begin{table}[htbp]
\centering
\small
\setlength{\tabcolsep}{3pt}
\resizebox{\columnwidth}{!}{\begin{tabular}{lcccc}
\toprule
 & \multicolumn{2}{c}{L2, $K$=127} & \multicolumn{2}{c}{L3, $K$=567} \\
Pre-filled answer & AUC & $|\hat{Y}|$ (gold 5.1) & AUC & $|\hat{Y}|$ (gold 6.5) \\
\midrule
\texttt{no}, dataset order (\bno) & 0.888 & 3.3 & 0.900 & 1.9 \\
\texttt{no}, alphabetical order & 0.897 & 3.2 & 0.902 & 2.8 \\
\texttt{no}, reversed order & 0.885 & 2.6 & 0.913 & 3.3 \\
\midrule
\texttt{no} + ``placeholder, not an answer'' & 0.887 & 2.9 & 0.900 & 1.6 \\
\texttt{?} + ``placeholder, not an answer'' & 0.831 & 76.5 & 0.844 & 292.4 \\
\texttt{unknown} & 0.818 & 46.3 & 0.807 & 227.2 \\
\midrule
codes A/B, pre-filled \texttt{B} & 0.873 & 2.5 & 0.897 & 1.3 \\
codes A/B, pre-filled \texttt{A} & 0.211 & 125.5 & 0.164 & 565.6 \\
\texttt{yes} & 0.278 & 125.1 & 0.190 & 565.0 \\
\midrule
\texttt{no}, labels not listed in the prompt & 0.802 & 0.8 & 0.812 & 0.7 \\
\bottomrule
\end{tabular}
}
\caption{What fills the sheet, Qwen3.6 on MultiEURLEX L2 and L3 (100 documents): macro AUC and mean predicted set
size. Top: label order; middle: placeholders, with the sentence ``the pre-filled token is a placeholder, not an
answer'' where marked; bottom: answer codes ``A'' (applies) / ``B'' defined in the prompt, and ``yes''; last row: the prompt does not list the
labels, which appear only on the sheet. With ``yes'' or ``A'' pre-filled every
label gets a confident yes, gold labels slightly less so than the rest (median log-odds $+8.6$ vs.\ $+10.1$ at
$K{=}127$), which inverts the ranking.}
\label{tab:sheet}
\end{table}

\paragraph{System prompt.}
\label{sec:prompt}
Before the final runs, we fixed a rule on held-out documents: drop the \texttt{jevify} system message only if this
raises mean AUC by at least $.005$. Dropping it changed mean AUC by $+.001$, so we kept it; on the reported documents
the differences lie within $\pm.011$ and are significant only on L3, in favour of no system message
(Table~\ref{tab:prompt}).

\begin{table*}[htbp]
\centering
\small
\begin{tabular}{lcccccc}
\toprule
 & \multicolumn{3}{c}{Held-out documents (choice)} & \multicolumn{3}{c}{Reported documents} \\
Dataset & jevify & none & $\Delta$ [95\% CI] & jevify & none & $\Delta$ [95\% CI] \\
\midrule
SemEval E-c & 0.847 & 0.838 & -0.009 {\scriptsize[-0.015,-0.003]} & 0.849 & 0.856 & +0.007 {\scriptsize[-0.004,+0.019]} \\
GoEmotions & 0.876 & 0.875 & -0.001 {\scriptsize[-0.009,+0.008]} & 0.854 & 0.845 & -0.010 {\scriptsize[-0.018,+0.002]} \\
Reuters & 0.991 & 0.992 & +0.000 {\scriptsize[-0.001,+0.002]} & 0.994 & 0.996 & +0.002 {\scriptsize[-0.001,+0.005]} \\
EUR-LEX & 0.899 & 0.897 & -0.002 {\scriptsize[-0.007,+0.003]} & 0.902 & 0.902 & +0.000 {\scriptsize[-0.007,+0.007]} \\
MultiEURLEX L1 & 0.827 & 0.833 & +0.006 {\scriptsize[-0.000,+0.013]} & 0.841 & 0.835 & -0.006 {\scriptsize[-0.020,+0.007]} \\
MultiEURLEX L2 & 0.891 & 0.897 & +0.006 {\scriptsize[-0.000,+0.011]} & 0.888 & 0.898 & +0.010 {\scriptsize[-0.002,+0.018]} \\
MultiEURLEX L3 & 0.899 & 0.902 & +0.003 {\scriptsize[-0.004,+0.008]} & 0.900 & 0.911 & +0.011 {\scriptsize[+0.003,+0.018]} \\
\midrule
Mean & 0.890 & 0.891 & +0.001 & & & \\
\bottomrule
\end{tabular}

\caption{\bno{} (Qwen3.6) with the \texttt{jevify} system message and without any system message: macro AUC on the held-out documents
101--500 (SemEval, GoEmotions: 201--500), where the choice was made, and on the reported documents, with the paired 95\%
bootstrap interval of the difference $\Delta$ = none $-$ \texttt{jevify}.}
\label{tab:prompt}
\end{table*}

\begin{table*}[htbp]
\centering
\small
\resizebox{\textwidth}{!}{\begin{tabular}{lrrrrrrrrr}
\toprule
Dataset ($K$) & \multicolumn{2}{c}{\bno{} (1 pass)} & \multicolumn{2}{c}{Isolated lines ($K$)} & \multicolumn{2}{c}{Per-label prompts ($K$)} & \multicolumn{3}{c}{Jacobi} \\
\cmidrule(lr){2-3}\cmidrule(lr){4-5}\cmidrule(lr){6-7}\cmidrule(lr){8-10}
 & tokens & s & tokens & s & tokens & s & passes & tokens & s \\
\midrule
SemEval E-c (11) & 209 & 0.4 & 188 & 0.7 & 343 & 1.5 & 2.2 & 456 & 0.9 \\
GoEmotions (28) & 337 & 0.6 & 282 & 1.4 & 742 & 3.4 & 2.5 & 833 & 1.5 \\
Reuters (90) & 1082 & 1.6 & 903 & 4.5 & 2410 & 10.7 & 2.4 & 2616 & 3.9 \\
EUR-LEX (100) & 1620 & 2.4 & 1421 & 6.2 & 3014 & 12.6 & 3.4 & 5496 & 8.0 \\
MultiEURLEX L1 (21) & 756 & 1.1 & 715 & 1.8 & 1026 & 3.2 & 2.8 & 2112 & 3.1 \\
MultiEURLEX L2 (127) & 1897 & 2.7 & 1644 & 7.6 & 3682 & 15.8 & 3.4 & 6483 & 9.2 \\
MultiEURLEX L3 (567) & 6197 & 9.6 & 5064 & 30.6 & 14472 & 67.0 & 4.7 & 28886 & 44.9 \\
\bottomrule
\end{tabular}
}
\caption{Cost per document with Qwen3.6 (llama.cpp, Apple M4 Pro): tokens processed and seconds. Per-label prompts
and isolated lines share a cached prefix and run their $K$ continuations one by one; Jacobi: mean passes to the fixed
point (at most 40 passes; the cap was never reached).}
\label{tab:cost}
\end{table*}

\begin{table*}[htbp]
\centering
\small
\begin{tabular}{lccccccccc}
\toprule
& \multicolumn{3}{c}{bf16} & \multicolumn{3}{c}{Q8\_0} & \multicolumn{3}{c}{IQ3\_XXS} \\
\cmidrule(lr){2-4} \cmidrule(lr){5-7} \cmidrule(lr){8-10}
Dataset & \bno{} & Per-label & $\Delta$ & \bno{} & Per-label & $\Delta$ & \bno{} & Per-label & $\Delta$ \\
\midrule
SemEval E-c & 0.841 & 0.785 & +0.056$^{*}$ & 0.840 & 0.786 & +0.054$^{*}$ & 0.819 & 0.788 & +0.031 \\
GoEmotions & 0.857 & 0.804 & +0.053$^{*}$ & 0.858 & 0.804 & +0.054$^{*}$ & 0.801 & 0.763 & +0.038$^{*}$ \\
Reuters & 0.963 & 0.944 & +0.019 & 0.960 & 0.947 & +0.013 & 0.959 & 0.930 & +0.030$^{*}$ \\
EUR-LEX & 0.883 & 0.833 & +0.050$^{*}$ & 0.883 & 0.834 & +0.049$^{*}$ & 0.841 & 0.823 & +0.017 \\
\bottomrule
\end{tabular}

\caption{Quantisation check with Qwen3-4B-Instruct-2507: bf16 (Hugging Face, Table~\ref{tab:small}) and two GGUF
formats in llama.cpp, near-lossless 8-bit (Q8\_0) and 3-bit (Unsloth UD-IQ3\_XXS, harsher than the main model's
UD-IQ3\_S). Macro AUC on the same documents (SemEval, GoEmotions: 200; Reuters, EUR-LEX: 100); $\Delta$ = \bno{}
$-$ per-label prompts; $^{*}$: paired 95\% bootstrap interval (300 resamples) excludes zero.}
\label{tab:quant}
\end{table*}

\begin{table*}[htbp]
\centering
\small
\begin{tabular}{lccccccccc}
\toprule
& \multicolumn{3}{c}{$K$=21} & \multicolumn{3}{c}{$K$=127} & \multicolumn{3}{c}{$K$=567} \\
\cmidrule(lr){2-4} \cmidrule(lr){5-7} \cmidrule(lr){8-10}
Method & AUC & P & R & AUC & P & R & AUC & P & R \\
\midrule
\bno{} & 0.925 & 0.24 & 0.63 & 0.935 & 0.47 & 0.36 & 0.917 & 0.81 & 0.14 \\
Isolated lines & 0.910 & 0.12 & 0.79 & 0.904 & 0.18 & 0.71 & 0.934 & 0.18 & 0.59 \\
Per-label prompts & 0.880 & 0.44 & 0.04 & 0.880 & 0.44 & 0.04 & 0.880 & 0.44 & 0.04 \\
\bottomrule
\end{tabular}

\caption{The same labels on longer sheets (Qwen3.6, MultiEURLEX, first 100 documents): 21 EuroVoc level-3 labels with
at least one gold document, scored alone ($K{=}21$), among 106 other random level-3 labels ($K{=}127$) or among all
567; labels keep the dataset order. Macro AUC and micro precision / recall at $P\ge0.5$ over the 21 labels, mean over
three random draws. Per-label prompts never see the other labels, so their scores do not depend on $K$.}
\label{tab:distract}
\end{table*}

\begin{table*}[htbp]
\centering
\small
\resizebox{\textwidth}{!}{\begin{tabular}{lccccccc}
\toprule
Label set ($K$) & Labels ($\ge$1 / $\ge$5) & \bno{} & Isolated lines & Jacobi & Per-label prompts & Zero-shot NLI & Embedding sim. \\
\midrule
SemEval E-c (11) & 11 / 11 & 0.799 & 0.764$^{*}$ & 0.803 & \textbf{0.821$^{*}$} & 0.771 & 0.735$^{*}$ \\
GoEmotions (28) & 26 / 17 & \textbf{0.567} & 0.427$^{*}$ & 0.514$^{*}$ & 0.439$^{*}$ & 0.394$^{*}$ & 0.330$^{*}$ \\
Reuters (90) & 37 / 8 & \textbf{0.894} & 0.882 & 0.875 & 0.710$^{*}$ & 0.515$^{*}$ & 0.481$^{*}$ \\
EUR-LEX (100) & 87 / 32 & 0.373 & 0.405$^{*}$ & 0.422$^{*}$ & \textbf{0.434$^{*}$} & 0.331$^{*}$ & 0.225$^{*}$ \\
MultiEURLEX L1 (21) & 20 / 17 & \textbf{0.658} & 0.579$^{*}$ & 0.565$^{*}$ & 0.616$^{*}$ & 0.444$^{*}$ & 0.438$^{*}$ \\
MultiEURLEX L2 (127) & 90 / 34 & \textbf{0.487} & 0.441$^{*}$ & 0.461$^{*}$ & 0.419$^{*}$ & 0.317$^{*}$ & 0.219$^{*}$ \\
MultiEURLEX L3 (567) & 201 / 38 & 0.264 & 0.279 & \textbf{0.290$^{*}$} & 0.225$^{*}$ & 0.121$^{*}$ & 0.115$^{*}$ \\
\bottomrule
\end{tabular}
}
\caption{Ranking the labels of each document (Qwen3.6 and baselines): label ranking average precision (LRAP), mean over
documents with a gold label; $^{*}$: paired 95\% bootstrap interval of the difference to \bno{} excludes zero. Second
column: labels with at least one / five gold documents in the sample, over which macro AUC is computed.}
\label{tab:rank}
\end{table*}

\begin{table*}[htbp]
\centering
\small
\begin{tabular}{llcccc}
\toprule
Model & Method & SemEval E-c & GoEmotions & Reuters & EUR-LEX \\
\midrule
Qwen3-4B & \bno{} & 0.841 (2.3) & 0.857 (3.7) & 0.963 (2.0) & 0.883 (8.1) \\
 & Jacobi & 0.845 (2.4) & 0.818 (3.4) & 0.977 (2.5) & 0.884 (13.6) \\
 & Isolated lines & 0.843 (3.7) & 0.820 (7.5) & 0.967 (5.7) & 0.883 (20.0) \\
 & Per-label prompts & 0.785 (5.1) & 0.804 (6.8) & 0.944 (6.0) & 0.833 (19.5) \\
 & Pre-filled `unknown' & 0.832 (2.0) & 0.773 (4.8) & 0.934 (16.8) & 0.846 (16.9) \\
 & Pre-filled `?' & 0.816 (4.6) & 0.766 (18.2) & 0.931 (71.2) & 0.856 (76.1) \\
 & Blank & 0.826 (3.5) & 0.784 (7.7) & 0.943 (48.5) & 0.768 (68.2) \\
 & Pre-filled `yes' & 0.775 (6.1) & 0.553 (23.0) & 0.399 (86.9) & 0.754 (93.3) \\
\midrule
Llama-3.2-3B & \bno{} & 0.829 (1.4) & 0.811 (3.0) & 0.960 (4.4) & 0.866 (9.4) \\
 & Jacobi & 0.825 (1.5) & 0.788 (2.6) & 0.927 (13.6) & 0.739 (64.9) \\
 & Isolated lines & 0.852 (2.1) & 0.795 (3.2) & 0.930 (5.3) & 0.870 (30.0) \\
 & Per-label prompts & 0.713 (8.9) & 0.642 (21.9) & 0.818 (75.6) & 0.812 (82.6) \\
 & Pre-filled `unknown' & 0.813 (1.7) & 0.793 (6.8) & 0.938 (38.6) & 0.833 (71.7) \\
 & Pre-filled `?' & 0.809 (2.1) & 0.797 (7.8) & 0.935 (53.3) & 0.810 (70.1) \\
 & Blank & 0.801 (1.6) & 0.790 (3.0) & 0.935 (35.1) & 0.765 (14.1) \\
 & Pre-filled `yes' & 0.753 (6.5) & 0.741 (23.6) & 0.597 (85.1) & 0.692 (94.4) \\
\midrule
Gemma-3-4B & \bno{} & 0.830 (2.8) & 0.774 (3.8) & 0.976 (2.5) & 0.839 (7.5) \\
 & Jacobi & 0.838 (2.7) & 0.788 (2.9) & 0.956 (15.8) & 0.829 (31.9) \\
 & Isolated lines & 0.845 (4.5) & 0.794 (12.0) & 0.983 (31.8) & 0.837 (50.5) \\
 & Per-label prompts & 0.835 (3.6) & 0.751 (11.4) & 0.954 (14.3) & 0.839 (17.9) \\
 & Pre-filled `unknown' & 0.791 (2.6) & 0.690 (3.5) & 0.946 (6.7) & 0.832 (26.8) \\
 & Pre-filled `?' & 0.778 (3.7) & 0.699 (7.7) & 0.894 (36.0) & 0.778 (86.5) \\
 & Blank & 0.774 (4.0) & 0.674 (6.2) & 0.730 (17.2) & 0.671 (86.2) \\
 & Pre-filled `yes' & 0.797 (6.3) & 0.761 (24.4) & 0.621 (87.4) & 0.779 (93.9) \\
\bottomrule
\end{tabular}

\caption{Small models (bf16): macro AUC (mean predicted set size) per method, first 100--200 documents.}
\label{tab:small}
\end{table*}

\begin{table*}[htbp]
\centering
\scriptsize
\begin{tabular}{llccc}
\toprule
Dataset & Method & Macro AUC [95\% CI] & Micro-F1 & $|\hat{Y}|$ / $|Y|$ \\
\midrule
\multirow{8}{*}{SemEval E-c} & \bno{} (pre-filled `no') & 0.849\,{\scriptsize[0.816, 0.880]} & 0.606 & 1.6 / 2.4 \\
 & Pre-filled `unknown' (YOFO) & 0.796\,{\scriptsize[0.761, 0.833]} & 0.517 & 4.0 / 2.4 \\
 & Jacobi (own answers) & 0.851\,{\scriptsize[0.814, 0.882]} & 0.611 & 1.6 / 2.4 \\
 & Isolated lines & 0.830\,{\scriptsize[0.795, 0.868]} & 0.599 & 2.3 / 2.4 \\
 & Per-label prompts & 0.844\,{\scriptsize[0.816, 0.871]} & 0.514 & 1.0 / 2.4 \\
 & Compare-to-None & 0.804\,{\scriptsize[0.763, 0.840]} & 0.455 & 7.3 / 2.4 \\
 & Zero-shot NLI & 0.840\,{\scriptsize[0.805, 0.875]} & 0.616 & 3.4 / 2.4 \\
 & Embedding similarity & 0.712\,{\scriptsize[0.672, 0.752]} & -- & -- \\
\midrule
\multirow{8}{*}{GoEmotions} & \bno{} (pre-filled `no') & 0.854\,{\scriptsize[0.829, 0.884]} & 0.404 & 1.8 / 1.1 \\
 & Pre-filled `unknown' (YOFO) & 0.805\,{\scriptsize[0.773, 0.843]} & 0.165 & 7.3 / 1.1 \\
 & Jacobi (own answers) & 0.841\,{\scriptsize[0.816, 0.875]} & 0.358 & 1.6 / 1.1 \\
 & Isolated lines & 0.851\,{\scriptsize[0.824, 0.877]} & 0.217 & 4.4 / 1.1 \\
 & Per-label prompts & 0.840\,{\scriptsize[0.806, 0.864]} & 0.262 & 1.8 / 1.1 \\
 & Compare-to-None & 0.816\,{\scriptsize[0.781, 0.860]} & 0.181 & 9.7 / 1.1 \\
 & Zero-shot NLI & 0.860\,{\scriptsize[0.821, 0.882]} & 0.128 & 9.4 / 1.1 \\
 & Embedding similarity & 0.742\,{\scriptsize[0.687, 0.772]} & -- & -- \\
\midrule
\multirow{8}{*}{Reuters} & \bno{} (pre-filled `no') & 0.994\,{\scriptsize[0.990, 0.998]} & 0.695 & 1.8 / 1.4 \\
 & Pre-filled `unknown' (YOFO) & 0.936\,{\scriptsize[0.907, 0.988]} & 0.093 & 26.4 / 1.4 \\
 & Jacobi (own answers) & 0.994\,{\scriptsize[0.989, 0.998]} & 0.681 & 2.3 / 1.4 \\
 & Isolated lines & 0.995\,{\scriptsize[0.988, 0.998]} & 0.557 & 3.1 / 1.4 \\
 & Per-label prompts & 0.981\,{\scriptsize[0.964, 0.993]} & 0.410 & 0.7 / 1.4 \\
 & Compare-to-None & 0.986\,{\scriptsize[0.978, 0.992]} & 0.218 & 10.8 / 1.4 \\
 & Zero-shot NLI & 0.931\,{\scriptsize[0.901, 0.952]} & 0.333 & 3.7 / 1.4 \\
 & Embedding similarity & 0.896\,{\scriptsize[0.859, 0.925]} & -- & -- \\
\midrule
\multirow{8}{*}{EUR-LEX} & \bno{} (pre-filled `no') & 0.902\,{\scriptsize[0.877, 0.915]} & 0.302 & 3.1 / 5.2 \\
 & Pre-filled `unknown' (YOFO) & 0.852\,{\scriptsize[0.827, 0.876]} & 0.216 & 33.0 / 5.2 \\
 & Jacobi (own answers) & 0.900\,{\scriptsize[0.876, 0.917]} & 0.383 & 5.5 / 5.2 \\
 & Isolated lines & 0.896\,{\scriptsize[0.870, 0.910]} & 0.337 & 12.7 / 5.2 \\
 & Per-label prompts & 0.862\,{\scriptsize[0.833, 0.881]} & 0.140 & 0.8 / 5.2 \\
 & Compare-to-None & 0.784\,{\scriptsize[0.745, 0.811]} & 0.155 & 52.6 / 5.2 \\
 & Zero-shot NLI & 0.794\,{\scriptsize[0.760, 0.820]} & 0.259 & 20.4 / 5.2 \\
 & Embedding similarity & 0.794\,{\scriptsize[0.762, 0.813]} & -- & -- \\
\midrule
\multirow{8}{*}{MultiEURLEX L1} & \bno{} (pre-filled `no') & 0.841\,{\scriptsize[0.806, 0.883]} & 0.526 & 3.4 / 3.6 \\
 & Pre-filled `unknown' (YOFO) & 0.800\,{\scriptsize[0.759, 0.850]} & 0.463 & 8.3 / 3.6 \\
 & Jacobi (own answers) & 0.847\,{\scriptsize[0.816, 0.888]} & 0.530 & 4.7 / 3.6 \\
 & Isolated lines & 0.842\,{\scriptsize[0.809, 0.879]} & 0.508 & 6.1 / 3.6 \\
 & Per-label prompts & 0.819\,{\scriptsize[0.780, 0.855]} & 0.301 & 1.0 / 3.6 \\
 & Compare-to-None & 0.781\,{\scriptsize[0.740, 0.827]} & 0.312 & 17.4 / 3.6 \\
 & Zero-shot NLI & 0.735\,{\scriptsize[0.695, 0.779]} & 0.411 & 7.6 / 3.6 \\
 & Embedding similarity & 0.790\,{\scriptsize[0.750, 0.820]} & -- & -- \\
\midrule
\multirow{8}{*}{MultiEURLEX L2} & \bno{} (pre-filled `no') & 0.888\,{\scriptsize[0.869, 0.906]} & 0.392 & 3.3 / 5.1 \\
 & Pre-filled `unknown' (YOFO) & 0.818\,{\scriptsize[0.798, 0.845]} & 0.165 & 46.3 / 5.1 \\
 & Jacobi (own answers) & 0.872\,{\scriptsize[0.851, 0.895]} & 0.419 & 5.8 / 5.1 \\
 & Isolated lines & 0.884\,{\scriptsize[0.867, 0.900]} & 0.381 & 9.6 / 5.1 \\
 & Per-label prompts & 0.863\,{\scriptsize[0.835, 0.883]} & 0.172 & 1.1 / 5.1 \\
 & Compare-to-None & 0.808\,{\scriptsize[0.778, 0.835]} & 0.151 & 50.6 / 5.1 \\
 & Zero-shot NLI & 0.792\,{\scriptsize[0.762, 0.821]} & 0.233 & 24.1 / 5.1 \\
 & Embedding similarity & 0.837\,{\scriptsize[0.803, 0.851]} & -- & -- \\
\midrule
\multirow{8}{*}{MultiEURLEX L3} & \bno{} (pre-filled `no') & 0.900\,{\scriptsize[0.881, 0.915]} & 0.144 & 1.9 / 6.5 \\
 & Pre-filled `unknown' (YOFO) & 0.807\,{\scriptsize[0.784, 0.823]} & 0.047 & 227.2 / 6.5 \\
 & Jacobi (own answers) & 0.912\,{\scriptsize[0.892, 0.922]} & 0.241 & 7.7 / 6.5 \\
 & Isolated lines & 0.902\,{\scriptsize[0.883, 0.911]} & 0.191 & 30.4 / 6.5 \\
 & Per-label prompts & 0.868\,{\scriptsize[0.851, 0.886]} & 0.088 & 1.5 / 6.5 \\
 & Compare-to-None & 0.813\,{\scriptsize[0.781, 0.833]} & 0.043 & 177.6 / 6.5 \\
 & Zero-shot NLI & 0.831\,{\scriptsize[0.809, 0.852]} & 0.096 & 89.5 / 6.5 \\
 & Embedding similarity & 0.844\,{\scriptsize[0.814, 0.855]} & -- & -- \\
\bottomrule
\end{tabular}

\caption{Qwen3.6 and baselines: macro AUC with 95\% bootstrap interval, micro-F1 at $P\ge0.5$, and mean predicted /
gold set size.}
\label{tab:ci}
\end{table*}

\end{document}